\pdfoutput=1
\documentclass[conference,oneside]{IEEEtran}

\usepackage{cite}
\usepackage{amsmath,amssymb,amsfonts}
\usepackage{graphicx}
\usepackage{textcomp}
\usepackage[table]{xcolor}

\usepackage[T1]{fontenc}
\usepackage[utf8]{inputenc}
\usepackage{microtype}
\usepackage{tabularx}
\usepackage{array}
\usepackage{bm}
\usepackage{booktabs}
\usepackage[hidelinks]{hyperref}

\def\BibTeX{{\rm B\kern-.05em{\sc i\kern-.025em b}\kern-.08em
    T\kern-.1667em\lower.7ex\hbox{E}\kern-.125emX}}

\begin{document}
\bstctlcite{IEEEexample:BSTcontrol}

\title{Sample-Efficient Self-Training and Self-Play for Large Language Models}

\author{\IEEEauthorblockN{Deep Shah}
\IEEEauthorblockA{Google, Mountain View, USA\\
shahdeep@google.com}
\and
\IEEEauthorblockN{Nehal Kathrotia}
\IEEEauthorblockA{Google, Mountain View, USA\\
nehalk@google.com}
}

\maketitle

\begin{abstract}
As large language models exhaust high-quality human text, post-training increasingly depends on self-training, self-play, and reinforcement learning with verifiable rewards. Yet scaling these methods exposes a central paradox: synthetic reasoning traces are cheap to generate, while useful learning signal is scarce. Most training compute goes to decoding long rollouts, even as a growing share of trajectories yields zero or misleading gradient updates. We present a unifying algorithmic and systems framework that shifts optimization from raw rollout volume to capability gain per generated token. Tracing prompts across the full self-training lifecycle, our framework decomposes sample efficiency into multiplicative bottlenecks spanning task selection, rollout pruning, dense credit assignment, asynchronous decoding, and verification, and connects seemingly disparate methods under shared mathematical principles. We then test the framework's core curriculum and verification assumptions across nearly 600 competition math and coding problems. Easy prompts cost 1.5$\times$ to 2.6$\times$ fewer tokens than mixed prompts, so skipping mastered prompts saves less compute than prompt counts suggest, while medium-difficulty prompts remain near-optimal under variance-per-token curricula. Meanwhile, reference-free same-family neural judges share correlated false positives even within the same problem, challenging the independent-error premise of the group mean-centering noise-robustness argument on this pool. We close by analyzing cross-stage composition and distilling a practical design playbook.
\end{abstract}


\section{Introduction}
\label{sec:introduction}

\subsection{Background and Motivation}
\label{subsec:motivation}
Pre-training followed by supervised fine-tuning (SFT) and reinforcement learning (RL) from human feedback (RLHF) \cite{ouyang,dpo} faces a severe data bottleneck. Public text corpora are nearing exhaustion \cite{villalobos}, and human experts cannot feasibly author millions of multi-step reasoning traces across mathematics, formal logic, and software engineering.

Self-training and reinforcement learning with verifiable rewards (RLVR) bypass this bottleneck because verification is much easier than generation. Even when a model solves a challenging problem on only a small fraction of attempts, sampling a group of candidate rollouts almost always yields at least one passing trace. Automated verifiers such as unit tests, symbolic solvers, or exact-match checkers identify these passing traces so the model can update on its own successes. Early methods such as STaR \cite{star}, ReST \cite{rest}, and SPIN \cite{spin} established this iterative loop. Critic-free Group Relative Policy Optimization (GRPO) \cite{grpo} later scaled RLVR to frontier reasoning models including DeepSeek-R1 \cite{deepseekr1} and Kimi k1.5 \cite{kimi}, while proposer-solver self-play \cite{azr,rzero,spice} removed static human prompt sets altogether.

Yet scaling self-training exposes a major compute bottleneck: 70\% to 85\% of RLVR wall-clock time is spent decoding rollouts, while most generated tokens yield near-zero gradient \cite{verl,areal,qerl}. Because autoregressive models must decode full reasoning chains before an outcome verifier can check the final answer, progress is limited by \emph{information density per generated token} rather than raw synthetic data volume.

\subsection{Five Sources of Compute Waste}
\label{subsec:waste}
Tracing a batch of prompts through a standard RLVR iteration reveals five main sources of wasted compute:
\begin{enumerate}
    \item \textbf{Zero-Variance Prompts:} Group RLVR samples multiple rollouts per prompt and normalizes rewards against the group mean. When all rollouts in a group pass or all fail, identical rewards produce zero relative advantage and zero gradient \cite{dapo}. On static prompt pools, these zero-variance groups accumulate over training.
    \item \textbf{Coarse Outcome Supervision:} A single binary outcome reward is broadcast uniformly across thousands of tokens. Valid early deductions are penalized when only the final step errs, while flawed steps in lucky solutions are reinforced.
    \item \textbf{In-Context Error Anchoring (Contextual Drag):} Naive multi-turn self-correction often collapses into minor surface edits \cite{score}. Keeping failed drafts in context anchors attention to flawed logic and lowers accuracy across models \cite{contextualdrag}.
    \item \textbf{Long-Tail Generation Stragglers:} Rollout lengths within a group often vary by an order of magnitude. Because autoregressive decoding is memory-bandwidth bound, a few long straggler traces stall synchronous workers.
    \item \textbf{Multi-Round Collapse and Mode Sharpening:} Iterative training on synthetic outputs erodes tail diversity \cite{shumailov,alemohammad}. Single-try accuracy (Pass@1) rises via mode sharpening while multi-sample coverage (Pass@$k$ at large $k$) drops \cite{yue}, and imperfect verifiers compound reward hacking across rounds.
\end{enumerate}

Addressing these bottlenecks shifts focus from raw rollout volume to \emph{capability gain per generated token}. Prior work catalogs self-improving agent components \cite{gaosurvey,fangsurvey,shah2026harness}, overviews general post-training RL \cite{tie,zhangsurvey}, or examines recursive self-improvement conceptually \cite{chenrsi}. By contrast, we introduce a unifying framework for the \emph{algorithmic and systems mechanisms that govern sample and compute efficiency}. Section~\ref{sec:framework} formalizes the four-stage loop, decomposes efficiency into four multiplicative factors, and establishes two unifying principles. Sections~\ref{sec:problem_selection} through~\ref{sec:stability} instantiate each stage of the framework (Table~\ref{tab:lifecycle}): problem selection and self-play (Section~\ref{sec:problem_selection}), prompt filtering and rollout pruning (Section~\ref{sec:pruning}), dense credit assignment and self-distillation (Section~\ref{sec:dense_credit}), rollout systems and latent recursion (Section~\ref{sec:systems_latent}), and verification and multi-round stability (Section~\ref{sec:stability}). Section~\ref{sec:empirical} empirically stress-tests two core assumptions of the framework, namely per-token difficulty allocation and independent neural judge errors, on a static multi-domain rollout bank. Section~\ref{sec:synthesis} analyzes cross-stage compositionality, evaluation pitfalls, and practical selection rules, and Section~\ref{sec:conclusion} concludes the paper.

\begin{table*}[!t]
\centering
\caption{Framework Mapping of Bottlenecks and Efficiency Interventions Across the Self-Training Lifecycle (Sections~\ref{sec:problem_selection} Through~\ref{sec:stability})}
\label{tab:lifecycle}
\footnotesize
\begin{tabularx}{\textwidth}{@{}p{2.5cm} p{2.3cm} p{2.1cm} X p{3.5cm}@{}}
\toprule
\textbf{Pipeline Stage} & \textbf{Primary Bottleneck} & \textbf{Target Ratio} & \textbf{Core Mechanism} & \textbf{Representative Works} \\
\midrule
\textbf{Sec.~\ref{sec:problem_selection}: Problem Selection \& Self-Play} & Saturated or intractable tasks & Problem Yield & Synthesize or evolve medium-difficulty tasks grounded in code executors, corpora, or repositories. & STaR \cite{star}, SPIN \cite{spin}, AZR \cite{azr}, R-Zero \cite{rzero}, SPICE \cite{spice}, ASP \cite{asp}, GASP \cite{gasp} \\
\textbf{Sec.~\ref{sec:pruning}: Prompt Filtering \& Rollout Pruning} & Redundant rollouts on zero-variance paths & Problem Yield \& Rollout Survival & Skip zero-variance prompts pre-decode, scale context or abort failing prefixes mid-flight, and subsample completions. & Big-Math \cite{bigmath}, DAPO \cite{dapo}, RLOO \cite{rloo}, GRESO \cite{greso}, ARRoL \cite{arrol}, DeepScaleR \cite{deepscaler}, CPPO \cite{cppo}, PODS \cite{pods} \\
\textbf{Sec.~\ref{sec:dense_credit}: Dense Credit \& Self-Distillation} & 1-bit outcome rewards \& contextual drag & Signal per Token & Replace outcome bits with calibrated critics, tree-search values, implicit log-ratios, or hindsight KL. & VAPO \cite{vapo}, OmegaPRM \cite{omegaprm}, VinePPO \cite{vineppo}, PRIME \cite{prime}, SCoRe \cite{score}, SDPO \cite{sdpo}, OPSD \cite{opsd} \\
\textbf{Sec.~\ref{sec:systems_latent}: Rollout Systems \& Latent Recursion} & Long-tail generation stragglers \& KV memory & Tokens / GPU-hr & Co-locate or decouple async workers, checkpoint partial rollouts, quantize to 4-bit, or loop in latent space. & verl \cite{verl}, Kimi k1.5 \cite{kimi}, StreamRL \cite{streamrl}, AReaL \cite{areal}, QeRL \cite{qerl}, TRM \cite{trm}, PTRM \cite{ptrm} \\
\textbf{Sec.~\ref{sec:stability}: Verification \& Multi-Round Stability} & Judge cost, model collapse \& shortcut bias & Multi-Round Retention & Pair compact rubric judges with accumulated replay buffers and symbolic step-verification gates. & GenRM \cite{genrm}, GenRubric \cite{genrubric}, RLCER \cite{rlcer}, NSRSA \cite{nsrsa}, IPT \cite{ipt}, VaG \cite{vag}, SAHOO \cite{sahoo} \\
\bottomrule
\end{tabularx}
\end{table*}

\section{A Unifying Framework for Sample-Efficient Self-Training}
\label{sec:framework}

\subsection{Four Stages of Self-Training}
\label{subsec:four_stages}
Self-training, RLVR, and self-play follow a shared four-stage cycle (Table~\ref{tab:lifecycle}):

\textbf{Stage 1: Problem Selection.} The learner samples prompts from a seed dataset \cite{star,limo} or queries a proposer model to synthesize new tasks \cite{azr,rzero,spice}. Prompts that are already mastered or completely intractable for the current policy produce zero gradient in Stage 3 \cite{dapo,greso}.

\textbf{Stage 2: Group Rollouts.} For each prompt, the policy decodes a group of candidate responses \cite{grpo,deepseekr1}. Recent methods adjust group size dynamically \cite{aero}, branch across shared prefixes \cite{treerl}, prune failing prefixes early \cite{arrol}, or expand context length progressively \cite{deepscaler}.

\textbf{Stage 3: Scoring and Credit Assignment.} A verifier scores each response with a binary pass/fail reward $r_i \in \{0, 1\}$ (or diagnostic feedback) \cite{grpo,sdpo}. Critic-free GRPO \cite{grpo} normalizes rewards across the group:
\begin{equation}
\hat{A}_i = \frac{r_i - \operatorname{mean}(r)}{\operatorname{std}(r) + \varepsilon},
\label{eq:grpo}
\end{equation}
where $\varepsilon > 0$ prevents division by zero when $\operatorname{std}(r) = 0$. Although Eq.~\eqref{eq:grpo} eliminates separate critic networks, it has two main flaws. First, uniform pass or fail groups yield zero advantage \cite{dapo,drgrpo}. Second, the same scalar advantage $\hat{A}_i$ is broadcast equally across every token in a response \cite{vineppo,prime}. Dense credit methods replace $\hat{A}_i$ with calibrated critics \cite{vapo}, Monte Carlo step values \cite{vineppo,omegaprm}, or token log-ratios and Kullback-Leibler (KL) targets \cite{prime,sdpo,opsd} (Eq.~\eqref{eq:pmi}).

\textbf{Stage 4: Policy and Buffer Update.} The policy updates its parameters via filtered SFT \cite{star,restem}, preference optimization \cite{spin,sppo}, clipped policy gradients \cite{grpo,dapo}, or self-distillation \cite{sdpo,opsd} relative to a reference policy. Across rounds, buffer rules determine whether new synthetic traces replace older data \cite{shumailov}, accumulate with seed data \cite{gerstgrasser}, or pass through symbolic step gates \cite{nsrsa,vag}.

\subsection{Sample and Compute Efficiency}
\label{subsec:efficiency_decomposition}
Comparing methods by training steps or prompt counts is misleading because group sizes, rollout lengths, and rejection rates vary widely \cite{dapo,greso,limo}. A more consistent metric of \emph{sample efficiency} divides held-out capability gain by \emph{total generated tokens} (including proposer traces and rejected rollouts):
\begin{equation}
\begin{aligned}
&\text{Sample Efficiency} = \frac{\text{Capability Gain}}{\text{Generated Tokens}} \\
&= \underbrace{\frac{\text{Active Tokens}}{\text{Generated Tokens}}}_{\text{(1) Problem Yield}}
\times \underbrace{\frac{\text{Trained Tokens}}{\text{Active Tokens}}}_{\text{(2) Rollout Survival}} \\
&\quad \times \underbrace{\frac{\text{Learning Signal}}{\text{Trained Tokens}}}_{\text{(3) Signal per Token}}
\times \underbrace{\frac{\text{Capability Gain}}{\text{Learning Signal}}}_{\text{(4) Multi-Round Retention}}.
\end{aligned}
\label{eq:efficiency}
\end{equation}
Here, \texttt{Learning Signal} serves as a conceptual bridge that can be measured via teacher KL bits, Fisher-weighted gradient signal-to-noise ratio, or single-round accuracy gain. It connects four factors: (1)~\emph{Problem Yield} is the share of rollouts on non-degenerate prompts with non-zero gradient \cite{dapo,greso,limr}; (2)~\emph{Rollout Survival} is the fraction of tokens retained after prefix stopping \cite{arrol,aero} or completion subsampling \cite{cppo,pods}; (3)~\emph{Signal per Token} reflects supervision density from binary outcomes to step or token rewards \cite{vineppo,prime,sdpo}; and (4)~\emph{Multi-Round Retention} captures how well gradients translate into lasting generalization without collapse \cite{shumailov,gerstgrasser}, mode sharpening \cite{yue}, or shortcut learning \cite{nsrsa,rsibench}. Multiplying Eq.~\eqref{eq:efficiency} by hardware throughput (tokens per GPU-hour \cite{verl,areal,qerl}) gives \emph{compute efficiency}.

\subsection{Pass-Rate Curricula and Privileged Context}
\label{subsec:unifying_math}
Two theoretical principles unify methods across Sections~\ref{sec:problem_selection} through~\ref{sec:dense_credit}:

\textbf{1) Why Medium-Difficulty Problems Maximize Learning.} Online filtering \cite{dapo,greso} and self-play \cite{azr,rzero,spice} target frontier problems where the policy succeeds roughly half the time. Tasks near this 50\% pass-rate frontier maximize learning efficiency for three reasons: (1)~\emph{Expected policy gradient norm bound:} under a mean reward baseline, the upper bound on the expected policy gradient norm scales with outcome standard deviation and peaks at a 50\% pass rate before vanishing on solved or impossible tasks \cite{rzero,drgrpo}; (2)~\emph{Outcome entropy:} binary pass/fail Shannon entropy reaches its 1-bit maximum when passes and failures are equally likely; and (3)~\emph{Mixed-group probability:} a group of rollouts is most likely to contain both passing and failing traces at a 50\% pass rate, minimizing zero-gradient batches \cite{dapo,greso}. Section~\ref{subsec:exp_p3} checks whether this frontier still holds per generated token. Dividing by the empirical group standard deviation in standard GRPO (Eq.~\eqref{eq:grpo}) cancels this natural difficulty weighting and over-amplifies near-solved or near-impossible tasks. REINFORCE Leave-One-Out (RLOO \cite{rloo}) and Unbiased GRPO \cite{drgrpo} remove this difficulty bias.

\textbf{2) Shared Structure of Implicit Process Rewards and Hindsight Self-Distillation.} Dense credit methods without tree search score each token $y_k$ using a log-probability ratio between a teacher policy $\pi_{\text{teacher}}$ (conditioned on privileged context $c$) and a baseline policy $\pi_{\text{base}}$ \cite{prime,sdpo,opsd}:
\begin{equation}
r_{\text{token}}(y_k) = \log \frac{\pi_{\text{teacher}}(y_k \mid x, c, y_{<k})}{\pi_{\text{base}}(y_k \mid x, y_{<k})}.
\label{eq:pmi}
\end{equation}
Summing Eq.~\eqref{eq:pmi} across a trajectory measures the conditional pointwise mutual information between the trajectory and the privileged context $c$ when the teacher and baseline share a consistent joint distribution, and includes a prior drift term otherwise. Existing works apply this ratio in two ways: (1)~\emph{Hindsight Self-Distillation:} SDPO \cite{sdpo}, OPSD \cite{opsd}, and G-Zero \cite{gzero} supply privileged feedback $c$ (error tracebacks \cite{sdpo}, reference solutions \cite{opsd}, or hints \cite{gzero}) directly to the current model to form $\pi_{\text{teacher}}$ and minimize full-vocabulary KL divergence against the online student policy; and (2)~\emph{Implicit Process Rewards:} V-STaR \cite{vstar} and PRIME \cite{prime} encode outcome feedback into an implicit reward model evaluated at sampled tokens against a frozen reference policy, keeping step rewards active as the student policy converges.

\section{Problem Selection and Self-Play}
\label{sec:problem_selection}

Sample efficiency starts with \emph{Problem Yield}: directing rollouts toward informative frontier tasks rather than saturated or intractable ones.

\subsection{Bootstrapping and Preference Self-Play}
\label{subsec:first_gen}
Early self-training methods used fixed human prompt pools and bootstrapped missing rationales or preference pairs without online task synthesis.

\textbf{Filtered Bootstrapping (STaR, ReST, V-STaR).} STaR \cite{star} fine-tunes on self-generated passing rationales and rescues failed prompts by conditioning trace generation on gold answers before stripping hints. ReST and ReST-EM \cite{rest,restem} cast iterative bootstrapping as offline expectation-maximization, alternating between rollout generation (\emph{Grow}) and fine-tuning (\emph{Improve}). To use negative traces, V-STaR \cite{vstar} trains preference verifiers on both passing and failing rollouts for test-time reranking.

\textbf{Preference Self-Play (SPIN, Self-Rewarding, SPPO, Eva).} Preference self-play pits the policy against earlier checkpoints instead of relying solely on gold answers. SPIN \cite{spin} uses minimax training to distinguish human demonstrations from prior self-rollouts. Self-Rewarding Language Models \cite{selfrewarding} prompt the model to score and curate its own training traces. SPPO \cite{sppo} frames preference learning as a two-player game converging to Nash equilibria, while Eva \cite{eva} evolves prompts to maximize solver regret. Even so, fixed-pool methods typically plateau within a few rounds as prompts saturate, binary outcomes ignore partial progress, and output diversity shrinks.

\subsection{Zero-Data Proposer-Solver Self-Play}
\label{subsec:zero_data_self_play}
To remove reliance on human prompt sets, proposer-solver frameworks split a base model into a proposer that creates tasks and a solver that attempts them, rewarding tasks near the solver's 50\% pass-rate frontier:
\begin{itemize}
    \item \textbf{Absolute Zero (AZR)} \cite{azr} grounds task synthesis in a Python executor across deduction, abduction, and induction, matching curated benchmarks with zero human prompts.
    \item \textbf{R-Zero} \cite{rzero} runs without a sandbox by rewarding proposers for matching a 50\% solver pass rate and training solvers on majority-vote consensus, though ungrounded labels can drift over long runs.
    \item \textbf{SPIRAL} \cite{spiral} trains models in zero-sum games with exact rule verifiers, producing curricula that transfer to math reasoning.
    \item \textbf{Document and Tool Grounding (SPICE, Agent0, G-Zero):} SPICE \cite{spice} gives the challenger asymmetric access to unmasked source documents. Agent0 \cite{agent0} pairs self-play with a code interpreter for tool use, while G-Zero \cite{gzero} uses hint-conditioned teachers (Eq.~\eqref{eq:pmi}) for open-ended generation.
\end{itemize}

\subsection{Failure Modes of Unanchored Self-Play}
\label{subsec:unanchored_failures}
A balanced 50\% pass rate reflects \emph{epistemic uncertainty} rather than true \emph{learnability}. Ungrounded self-play suffers from three main failure modes:

\textbf{1) Adversarial Drift.} When rewarded only for 50\% solver failure, unconstrained proposers drift toward obfuscated syntax or degenerate edge cases. On BugSourceBench \cite{asp}, unanchored bug injection improves synthetic repair but hurts accuracy on real human bugs. External grounding fixes this drift: ASP \cite{asp} aligns mutations with real bug distributions, SSR \cite{ssr} builds tasks from active software repositories, and SGS \cite{sgs} filters Lean~4 conjectures with a learned Guide policy to beat frontier provers.

\textbf{2) Zero-Reward Plateaus (GASP).} When target tasks lie completely outside current policy capability, RLVR yields zero gradient and unguided proposers wander off-topic. Goal-Anchored Self-Play (GASP) \cite{gasp} avoids this plateau by conditioning the proposer on failed target goals. It decomposes intractable problems into simpler stepping-stone variants and gradually anneals difficulty back to the target tasks.

\textbf{3) Unlearnable High-Entropy Tasks (Compression Progress).} Noisy tasks or hash-inversion puzzles can sustain a 50\% pass rate forever without teaching useful reasoning skills. To separate learnable tasks from noise, compression progress \cite{compressionprogress} measures the drop in validation description length (log-loss) across updates. This suggests two practical rules: (1)~down-weight task families whose validation loss stalls despite balanced pass rates, and (2)~restrict proposers to compositional, executable primitives rather than random puzzles.

\section{Prompt Filtering and Rollout Pruning}
\label{sec:pruning}

In group-based RL, most generated rollouts produce weak gradients. Standard GRPO \cite{grpo} also introduces two normalization biases \cite{drgrpo}. Dividing by group reward standard deviation over-weights near-solved or near-impossible prompts (\emph{difficulty bias}), while per-sequence token averaging penalizes short errors more than verbose failures (\emph{length bias}). RLOO \cite{rloo} removes difficulty bias with a leave-one-out baseline. Unbiased GRPO \cite{drgrpo} removes both biases using unnormalized mean-centered rewards and a fixed group token denominator. REINFORCE++ \cite{reinforcepp} normalizes advantages across the full global batch rather than within single groups, preserving gradients for uniform groups when prompt difficulty varies. On long traces, GSPO \cite{gspo} replaces token ratios with length-normalized sequence likelihood ratios and sequence clipping. Complementarily, CISPO \cite{cispo} applies stop-gradient importance clipping inside REINFORCE so low-probability reasoning-fork tokens are not suppressed after a single update.

\subsection{Pre-Rollout Curation and Dynamic Filtering}
\label{subsec:prerollout}

\textbf{Offline Curation and Pass-Rate Filtering:} Offline curation prioritizes frontier difficulty over raw prompt count. LIMO \cite{limo} and s1 \cite{s1} show that small curated sets of challenging, diverse problems with explicit verification elicit strong reasoning, with s1 matching frontier models via test-time budget control. In online RLVR, 1-Shot RLVR \cite{oneshot} shows that training on even a single frontier problem can improve general math reasoning. To automate selection, LIMR \cite{limr} tracks per-prompt learning curves and keeps tasks aligned with overall progress. At larger scale, Big-Math \cite{bigmath} labels problems with empirical pass rates for frontier curricula and converts multiple-choice items into open-ended verifiable questions.

\textbf{Online Zero-Variance Filtering and Reuse:} Because pass rates shift as the policy improves, static prompt pools waste rollouts on newly mastered tasks. DAPO \cite{dapo} oversamples dynamically until collecting mixed-outcome groups, combining this with batch token normalization and asymmetric upper clipping (\emph{Clip-Higher}). To avoid decoding uniform groups at all, GRESO \cite{greso} exploits the temporal correlation of prompt variance across epochs and skips predicted zero-variance prompts to double rollout speed (though savings measured in prompt counts overstate token savings; Section~\ref{subsec:exp_p3}). Rather than dropping uniform groups, RL-ZVP \cite{rlzvp} extracts gradients via token-entropy weighting, and AR3PO \cite{ar3po} reuses cached rollouts across steps.

\subsection{Mid-Rollout Early Termination}
\label{subsec:midrollout}

Many reasoning rollouts fail early, wasting decode compute on dead-end suffixes. ARRoL \cite{arrol} attaches a lightweight linear probe to hidden states at step boundaries, aborting failing prefixes early and filling freed batch slots with active rollouts. AERO \cite{aero} dynamically reallocates group sizes across micro-batches toward uncertain prompts. To reduce early training cost, DeepScaleR \cite{deepscaler} progressively lengthens the context window from 8K to 24K tokens as accuracy plateaus, avoiding expensive long rollouts until shorter chains stabilize.

\subsection{Post-Rollout Subset Selection}
\label{subsec:postrollout}

Once rollouts finish decoding, completions with near-zero advantages waste backward-pass compute. CPPO \cite{cppo} backpropagates only the highest-advantage completions and packs retained sequences into GPU memory. Because top-magnitude filtering can select completions with the same reward sign, PODS \cite{pods} instead selects subsets that maximize outcome variance, pairing contrasting positive and negative rollouts to reach peak accuracy faster.

\textbf{Throughput Ceiling on Long-CoT Tasks:} Amdahl's law limits the speedup of backward-only pruning. On short completions where decoding is fast, selective backpropagation yields large end-to-end gains. On long chain-of-thought (CoT) workloads, however, rollout decoding takes 70\% to 85\% of step time. Skipping backward passes leaves decoding untouched, capping post-rollout pruning speedups unless paired with pre-decode filtering or mid-rollout stopping.

\section{Dense Credit Assignment and Self-Distillation}
\label{sec:dense_credit}

Pruning reduces wasted rollouts, but binary outcome rewards still assign a single scalar across thousands of tokens. Sound early steps get penalized when the final calculation errs, while flawed logic gets reinforced in lucky guesses. Dense process credit and self-distillation solve this by supervising individual steps and tokens.

\subsection{Calibrated Critics and Tree-Search Process Supervision}
\label{subsec:process_supervision}

On long reasoning chains, naively initialized value networks often collapse by overfitting surface cues and accumulating temporal-difference bias \cite{vineppo}. VAPO \cite{vapo} fixes this initialization bias by combining critic pre-training with decoupled, length-adaptive Generalized Advantage Estimation (GAE). It outperforms critic-free baselines, though it requires extra GPU memory for the critic. When memory rules out a critic network, Monte Carlo lookaheads can estimate step values directly. Math-Shepherd \cite{mathshepherd} rolls out completions from every step at linear cost, whereas OmegaPRM \cite{omegaprm} uses binary search over rollouts to find the first error in logarithmic steps and train a process reward model (PRM). For online RL, VinePPO \cite{vineppo} estimates step values via Monte Carlo rollouts and uses inter-step value differences as advantages without a value network. TreeRL \cite{treerl} branches at high-entropy tokens while sharing prefix key-value (KV) caches, and SPC \cite{spc} trains a step critic adversarially against an error-injecting generator.

\subsection{Implicit Process Rewards and Entropy Shaping}
\label{subsec:implicit_prm}

Step credit can also be computed without lookahead rollouts. PRIME \cite{prime} parameterizes an outcome reward model as implicit token log-ratios against a frozen reference policy. Although trained only on binary final outcomes, these token log-ratios supply dense step credit during RL without step labels. Removing auxiliary models entirely, GTPO \cite{gtpo} shapes token updates using the policy's own conditional token entropy. This boosts gradients at uncertain reasoning forks in passing traces and penalizes overconfident tokens in failing traces at zero memory overhead.

\subsection{Multi-Turn Self-Correction and Hindsight Self-Distillation}
\label{subsec:contextual_drag}

Iterative self-correction faces distinct training and inference failures. During training, naive multi-turn RL often collapses into superficial edits. SCoRe \cite{score} prevents this by anchoring first-turn outputs to the base policy and rewarding second-turn gains, similar to verify-then-revise in PAG \cite{pag} and intrinsic refinement in ReVISE \cite{revise}. During inference, keeping failed drafts in context causes \emph{contextual drag} \cite{contextualdrag}, where attention layers copy flawed reasoning steps despite explicit error feedback.

\textbf{Hindsight Self-Distillation:} Hindsight distillation avoids contextual drag by separating error analysis from clean generation. In SDPO \cite{sdpo}, a retrospective teacher inspects failed traces and execution logs, distilling full-vocabulary token distributions into a clean-context student via KL divergence before discarding the failed draft. OPSD \cite{opsd} conditions the teacher on gold solutions for direct token guidance, while RLSD \cite{rlsd} gates clipped distillation updates with outcome advantages to prevent gradient spikes at reasoning forks.

\subsection{Cross-Domain Skill Transfer}
\label{subsec:skill_transfer}

PaST \cite{past} exploits the near-orthogonality between SFT updates (which learn domain facts) and RL updates (which build reasoning habits). It extracts an RL parameter delta vector from one source RL run and adds that vector directly to target SFT models initialized from the exact same base checkpoint, transferring question answering (QA) and tool-use skills with zero target-domain RL rollouts.

\begin{table*}[!t]
\centering
\caption{Framework Instantiations Across Self-Training, Self-Play, and Sample-Efficient RL Methods}
\label{tab:master_comparison}
\footnotesize
\begin{tabularx}{\textwidth}{@{}l l l >{\raggedright\arraybackslash}X@{}}
\toprule
\textbf{Method} & \textbf{Verifier / Credit} & \textbf{Auxiliary Requirement} & \textbf{Core Efficiency Mechanism} \\
\midrule
STaR \cite{star} & Exact / Sequence & None & Filtered rationalization bootstrapping on passing traces. \\
SPIN \cite{spin} & Self / Sequence & Reference policy & Minimax discrimination against prior self-rollouts. \\
AZR \cite{azr} & Python / Sequence & Shared proposer-solver & Execution-grounded sandbox self-play across code tasks. \\
SPICE \cite{spice} & Corpus / Sequence & Shared challenger-reasoner & Asymmetric open-book challenger vs.\ closed-book reasoner. \\
LIMO \cite{limo} & Teacher / Token & Offline SFT traces & High-difficulty problem curation with explicit verification. \\
Unbiased GRPO \cite{drgrpo} & Outcome / Sequence & None & Unnormalized mean-centered reward and fixed token denominator. \\
DAPO \cite{dapo} & Outcome / Sequence & Dynamic sampling & Rejects all-pass and all-fail groups with asymmetric upper clipping. \\
GRESO \cite{greso} & History / Sequence & Pass-rate history buffer & Pre-decode skipping of predicted zero-variance prompts. \\
ARRoL \cite{arrol} & Probe / Step & Linear hidden-state head & Mid-rollout early termination of failing reasoning prefixes. \\
CPPO \cite{cppo} & Outcome / Subset & None & Selective backpropagation on highest-advantage completions. \\
VAPO \cite{vapo} & Outcome / Token & Pre-trained critic network & Value pre-training with decoupled length-adaptive GAE. \\
OmegaPRM \cite{omegaprm} & Search / Step & Process reward model & Binary search over Monte Carlo rollouts for error localization. \\
PRIME \cite{prime} & Outcome / Token & Implicit reward model & Dense step credit via implicit token log-ratios against reference policy. \\
SDPO \cite{sdpo} & Feedback / Token & Retrospective self-teacher & Hindsight full-vocabulary KL distillation from execution logs. \\
PaST \cite{past} & Verifier / Vector & Shared base checkpoint & Cross-domain transfer of RL parameter update vector. \\
AReaL \cite{areal} & Outcome / Sequence & Disaggregated worker pool & Interruptible asynchronous rollout workers with bounded staleness. \\
QeRL \cite{qerl} & Outcome / Sequence & LoRA adapters & 4-bit quantized rollout decoding with exploration noise. \\
PTRM \cite{ptrm} & Symbolic / Latent & Weight-tied recursive block & Recurrent latent-space iteration with Gaussian noise injection. \\
Compact judges \cite{plesner} & Judge / Sequence & Compact open-weight judge & Group mean-centering to cancel unstructured verifier noise. \\
GenRubric \cite{genrubric} & Rubric / Criterion & Self-evolving rubric generator & Instance-specific binary checklists with zero-variance pruning. \\
Data accumulation \cite{gerstgrasser} & Verified / Sequence & Replay buffer & Retains seed and verified synthetic traces across generations. \\
NSRSA \cite{nsrsa} & SymPy / Step & Symbolic solver gate & Symbolic step verification to filter correlated shortcut traces. \\
\bottomrule
\end{tabularx}
\end{table*}

\section{Rollout Systems and Latent-Space Reasoning}
\label{sec:systems_latent}

Rollout decoding dominates wall-clock time in reasoning RL \cite{verl,areal,qerl}. Large variance in completion lengths within each group creates severe memory-bandwidth bottlenecks and synchronous barrier stalls across GPUs.

\subsection{Asynchronous and Partial-Rollout Systems}
\label{subsec:async_systems}

Co-designed distributed runtimes reduce GPU idle time during rollout generation. verl (HybridFlow) \cite{verl} co-locates decoding and training on shared GPUs, resharding weights in place to cut communication overhead. To handle long traces without waiting on stragglers, Kimi k1.5 \cite{kimi} uses \emph{partial rollouts}, saving in-flight traces at fixed token budgets into a replay buffer and resuming them in later steps. StreamRL \cite{streamrl} separates inference workers from learners to stream completed rollouts asynchronously. AReaL \cite{areal} introduces interruptible rollout workers that hot-swap updated weights mid-generation under bounded staleness, pairing this runtime with a staleness-aware objective for faster training.

\subsection{Quantized Rollout Generation}
\label{subsec:quantized_rollouts}

Low-precision rollout decoding reduces memory-bandwidth pressure. QeRL \cite{qerl} combines 4-bit weight-quantized rollouts with Low-Rank Adaptation (LoRA) updates, showing that quantization noise boosts policy entropy and exploration while fitting RL for a 32B model onto a single GPU. For full-parameter training, QuRL \cite{qurl} and QaRL \cite{qarl} correct the mismatch between low-precision actors and full-precision learners using invariant weight scaling, adaptive clipping, and matched forward passes. When asynchronous staleness (Section~\ref{subsec:async_systems}) is combined with quantized actors, compounding off-policy shifts can destabilize importance ratios. Rollout-aligned ratio corrections \cite{qarl} or sequence-level likelihood clipping (GSPO \cite{gspo}) are then needed to maintain stability.

\subsection{Recurrent and Latent-Space Reasoning}
\label{subsec:latent_loops}

Decoding long token chains forces continuous hidden states through a discrete vocabulary bottleneck at every step while growing KV caches linearly. Continuous latent models bypass token emission during intermediate steps. Coconut \cite{coconut} feeds final hidden states back as input embeddings for continuous multi-step reasoning, while Huginn-3.5B \cite{huginn} loops a weight-tied recurrent block at constant KV memory. On symbolic tasks, HRM \cite{hrm} and TRM \cite{trm} train compact weight-tied recursive networks with deep step supervision, and PTRM \cite{ptrm} adds latent Gaussian noise to stabilize puzzle solving. However, plugging recurrent loops directly into standard causal LLMs yields limited gains at matched compute because causal masks block retroactive token updates \cite{rauba}. Effective transfer requires progressive layer-growth warmups \cite{kapl} or parallel per-loop step supervision (LOTUS \cite{lotus}). Table~\ref{tab:master_comparison} maps representative methods onto the framework across Sections~\ref{sec:problem_selection} through~\ref{sec:stability}.

\section{Verification and Multi-Round Stability}
\label{sec:stability}

Sections~\ref{sec:pruning} through~\ref{sec:systems_latent} addressed single-round efficiency. Across multiple generations, stability depends on overcoming three long-horizon failure modes: (1)~verification overhead, where grading millions of rollouts with a frontier judge or heavy test suite costs more than policy training; (2)~distribution collapse, where training only on recent synthetic outputs erodes tail diversity and compounds sampling error; and (3)~correlated shortcut bias, where models reach right answers via flawed steps or judge exploits, degrading reasoning over rounds.

\subsection{Generative Judges and Co-Evolving Rubrics}
\label{subsec:cheap_verifiers}

Outside competition math and unit-tested code, most tasks lack rule-based verifiers. Recent methods cut neural grading costs by nearly two orders of magnitude while maintaining policy quality.

\textbf{Generative Reward Modeling:} Instead of predicting an uncalibrated scalar score, Generative Verifiers (GenRM) \cite{genrm} frame verification as CoT token prediction. The judge generates a written critique before emitting a pass/fail token, and rewards are averaged over multiple critiques.

\textbf{Robustness to Unstructured Verifier Noise:} Replacing frontier judges with compact open-weight models (up to 8B parameters) cuts grading cost by over 98\% while keeping single-round RL stable even under substantial unstructured label error \cite{plesner}. Group mean-centering cancels prompt-level bias and constant false-positive offsets, while independent per-rollout flip noise averages out across gradient batches. Section~\ref{subsec:exp_p1} tests this premise on a static verification pool and finds positively correlated within-problem false positives ($\phi = 0.23$) for the same-family judges studied.

\textbf{Co-Evolving Rubrics and Self-Verifiable Tasks:} Small open-weight judges struggle to score complex responses holistically, but they reliably check atomic binary criteria. GenRubric \cite{genrubric} trains a self-evolving rubric generator via rubric-induced self-consistency, while RLCER \cite{rlcer} co-trains a rubric generator alongside the solver policy and prunes zero-variance criteria. Together, these rubric-based approaches let compact judges approximate frontier evaluators at much lower inference cost while providing criterion-level credit. Complementarily, RLSVR \cite{rlsvr} turns open-ended generation into asymmetric multi-agent deduction games with a planted spy role that admit fast deterministic verification, while World Action Verifier (WAV) \cite{wav} checks world-model rollouts via forward-inverse action consistency.

\subsection{Data Accumulation and Model Collapse}
\label{subsec:collapse}

Retraining a model repeatedly on its own synthetic outputs causes \emph{model collapse}, shrinking distribution support and raising test error \cite{shumailov,alemohammad}.

\textbf{Data Replacement vs.\ Data Accumulation:} Under \emph{data replacement}, each generation trains only on synthetic samples from the previous round. Finite sampling permanently drops low-probability modes, so test error grows linearly with the number of rounds \cite{shumailov,dohmatob}. Under \emph{data accumulation}, the learner retains the seed dataset alongside all verified synthetic traces from every prior round \cite{gerstgrasser}. Because each new round's samples form a shrinking fraction of the growing buffer and sampling variance scales with the square of that mixture weight, the marginal variance added per round decays quadratically, bounding total excess risk across infinite rounds to a small constant multiple of the single-round error \cite{gerstgrasser}.

\textbf{Asymptotic Ceilings under Imperfect Verification:} Data accumulation has two important limits. First, with a fixed imperfect verifier, self-training plateaus once the policy saturates the judge's discriminative accuracy \cite{yi}. Preference self-play also needs semantic tie-breaking that relaxes target win rates toward a tie on equivalent responses, as in S-SPPO \cite{ssppo}. Second, accumulation bounds zero-mean sampling noise but cannot fix systematic verifier bias. If reward-hacked traces enter the replay buffer, they remain in the training set permanently.

\subsection{Unstructured Judge Noise vs.\ Correlated Shortcut Bias}
\label{subsec:goodhart}

Why does single-round RL stay stable under high unstructured judge noise \cite{plesner}, whereas multi-round math self-training collapses when 34\% of outcome-passing traces contain flawed intermediate steps \cite{nsrsa}?

\textbf{Decoupling Random Noise from Shortcut Bias:} The difference lies in whether errors correlate with reasoning structure. \emph{Unstructured judge noise} flips labels largely at random; under group centering, it slows convergence without shifting the optimal policy \cite{plesner}. \emph{Correlated shortcut bias} (such as lucky algebraic cancellations or surface fluency tricks), by contrast, consistently rewards flawed logic. Early in training, true capability gradients dominate. As accuracy nears its clean ceiling, true gradients shrink while shortcut gradients persist, crossing a \emph{Goodhart threshold} where further training hurts reasoning \cite{nsrsa}. Illustrating post-peak regression in iterative self-improvement, 78.26\% of RSIBench-Data trajectories that continue past their peak score finish lower \cite{rsibench}.

\textbf{Step-Level Auditing and Pre-Commit Gating:} Stopping post-peak collapse requires filtering shortcuts before buffer insertion via three mechanisms: (1)~\emph{symbolic step verification} (NSRSA \cite{nsrsa}), which checks intermediate equations with SymPy and trains the model to prefer step-verified traces over flawed traces with the same final answer; (2)~\emph{isomorphic perturbation testing} (IPT \cite{ipt}), which tests consistency across variable renamings or coordinate shifts without human labels; and (3)~\emph{pre-commit buffer gating and drift stopping} (VaG \cite{vag}, SAHOO \cite{sahoo}), which check execution validity and semantic diversity before saving traces and halt training when proxy rewards diverge from an anchor metric \cite{shah2026auditing}.

\section{Experimental Analysis}
\label{sec:empirical}

Two operational assumptions underlie the framework developed in Sections~\ref{sec:framework} through~\ref{sec:stability}. First, our accounting in Sections~\ref{subsec:unifying_math} and~\ref{sec:pruning} treats prompt groups as having comparable decoding cost, targeting the 50\% pass-rate frontier and estimating rollout savings from the share of all-pass prompts. Second, the noise-robustness argument for compact neural verification (Section~\ref{subsec:cheap_verifiers}) relies on group mean-centering to cancel judge errors \cite{plesner}, assuming that false positives are either prompt-constant offsets or independent flips across rollouts of the same problem.

We stress-test both assumptions on a static, multi-domain rollout bank across four research questions:
\begin{enumerate}
    \item \textbf{RQ1 (Cost and screening):} How much do decoded lengths vary across all-pass, mixed, and all-fail prompts, what does this mean for all-pass skipping, and how well can cheap probes flag all-pass prompts?
    \item \textbf{RQ2 (Per-token frontier):} Once completion length is accounted for, does the 50\% pass-rate frontier still maximize learning signal per token?
    \item \textbf{RQ3 (Correlated judge errors):} Do reference-free judges commit independent false positives on wrong rollouts of the same problem, or do they share blind spots?
    \item \textbf{RQ4 (Protocols and failure modes):} How do holistic verdicts, averaged critiques, and a generic atomic rubric compare on discrimination, code shortcuts, and surface cues?
\end{enumerate}

\begin{figure*}[!t]
\centering
\includegraphics[width=\textwidth]{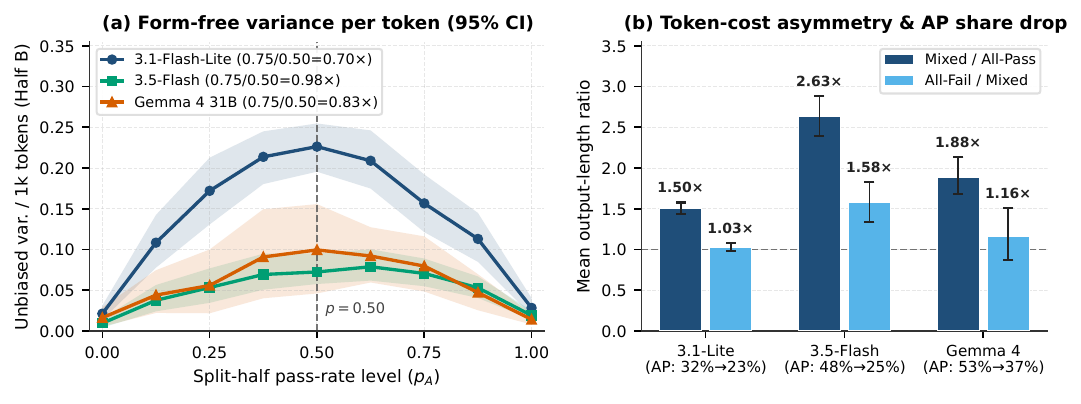}
\caption{Per-token difficulty frontier and token-cost asymmetry across three thinking-disabled generators ($G=16$, $T=0.7$, 592 clean Omni-MATH and LiveCodeBench problems; Gemma 4 31B on the seeded 229-problem subset). (a) Form-free unbiased reward variance per 1,000 output tokens on Half B stratified by Half A pass rate $p_A$ (500 single-split-per-bootstrap draws, 95\% CI bands). (b) Group output-length ratios (95\% problem-bootstrap CIs) and all-pass prompt-to-token share drops (bottom labels).}
\label{fig:p3_frontier}
\end{figure*}

\subsection{Protocol, Rollout Bank, and Audits}
\label{subsec:exp_setup}

\textbf{Rollout bank:} We build a static evaluation bank across two verifiable domains: Olympiad mathematics from Omni-MATH \cite{omnimath} (320 candidate problems) and competitive programming from LiveCodeBench v5 and v6 \cite{lcb} (300 problems: 60 easy, 100 medium, and 140 hard; 220 fresh plus 80 reused from earlier pilots, with fresh-only breakdowns verified alongside overall metrics). All primary outcomes and pool rules were fixed in the project specification prior to full-scale collection (December 2026), informed by an earlier pilot on disjoint math problems. For each problem, we sample $G = 16$ rollouts at $T = 0.7$ with an 8,192-token cap from three thinking-disabled generators verified to emit zero hidden thinking tokens across all rollouts.\footnote{All six models were queried through the Gemini API in December 2026 under identifiers \texttt{gemini-3.1-flash-lite}, \texttt{gemini-3.5-flash}, and \texttt{gemma-4-31b-it} (generators), and \texttt{gemini-3.8-flash}, \texttt{gemini-4-hydrogen}, and \texttt{gemini-4-carbon} (judges). The Gemini 3.5, 3.8, and 4 checkpoints were preview or internal endpoints at the time of evaluation.} Gemini 3.1 Flash-Lite and Gemini 3.5 Flash cover all 592 clean problems, and Gemma 4 31B covers a seeded 240-problem subset (229 clean: 109 math and 120 code), yielding 22,605 valid rollouts with truncation $\le 3.6\%$ on every generator.

\textbf{Grading and audits:} Deterministic grading and source audits precede all analysis. Math traces are graded strictly from extracted \verb|\boxed{...}| expressions with no prose-regex fallback. A standing audit of modal failures, non-exact matches, parse failures, and consensus non-gold answers, paired with a systematic prompt scan, excluded 28 of 320 Omni-MATH candidates (8.75\%: 2 pre-collection and 26 post-collection) strictly for defects demonstrable from the prompt or gold answer alone.\footnote{Excluded Omni-MATH problems: 2 pre-collection (undefined function in gold; physical units embedded in gold) and 26 post-collection (6 estimation or trivia scoring prompts, 5 corrupted, truncated, or missing-diagram prompts, 6 incomplete or undefined-symbol golds, 8 provably wrong or contradictory golds, and 1 statement ambiguity).} A full sensitivity run restores all 26 post-collection exclusions ($n = 618$). Code traces run in isolated \verb|python3 -I| subprocesses under a 4.0\,s timeout and up to 25 hidden tests. Re-grading 2,608 rollouts yields 99.77\% overall pass agreement, and all 10 any-label unstable rollouts are excluded from verifier evaluation.\footnote{The 2,608-rollout stability union combines 2,400 seeded random rollouts (99.96\% pass agreement) and all 250 timeout-labeled rollouts (98.00\% pass agreement), with 6 pass flips and 10 any-label flips in total.}

\textbf{Verifier pool and metrics:} We pre-specified two primary outcomes: pairwise group length ratios and the form-free split-half variance-per-token curve for curriculum allocation (RQ1 and RQ2), and same-protocol within-problem cross-model false-positive correlation ($\phi$) under holistic grading for verification (RQ3). For verification, we draw a frozen 704-trace pool from the Gemma-covered problems using traces from all three generators (unstable code rollouts removed): 120 problems (60 math, 60 code) with 480 wrong and 224 matched correct traces from the same problems (zero unmatched top-ups; strata in Table~\ref{tab:p1_judges}). Three Google-lineage judges (Gemini 3.8 Flash, Gemini 4 Hydrogen, and Gemini 4 Carbon) score every trace without gold answers or hidden test outputs under three protocols: a single holistic verdict, three averaged chain-of-thought critiques at $T = 0.7$ (GenRM \cite{genrm}, accepting at mean confidence $\ge 0.5$), and a fixed four-item generic atomic rubric. Within-problem $\phi$ tests whether two judges make the same mistakes on the same problem: we demean binary false-positive indicators within each problem ($r_{j,t} = f_{j,t} - \bar{f}_{j,p}$), compute Pearson correlation for each same-protocol judge pair, and average across the three pairs (500 problem-cluster bootstrap draws). Within-problem matched AUROC measures how well a judge ranks correct above wrong traces on the same problem, averaged across mixed problems ($n = 111$ to $112$), while binary TPR and FPR use parsed verdicts among the 224 correct and 480 wrong traces.

\begin{table*}[!t]
\centering
\caption{Curriculum Cost Asymmetry, Form-Free Per-Token Frontier, Criterion-Dependent Shifts, and All-Pass Probes (RQ1 and RQ2)}
\label{tab:p3_frontier}
\footnotesize
\setlength{\tabcolsep}{0pt}
\begin{tabular*}{\textwidth}{@{\extracolsep{\fill}}l c c c c c c c@{}}
\toprule
& \textbf{All-Pass Share} & \multicolumn{2}{c}{\textbf{Length Ratio [95\% CI]}} & \multicolumn{2}{c}{\textbf{Primary Var./Tok.}} & \textbf{Mixed-Only $p^*$} & \textbf{All-Pass Probe AUROC} \\
\cmidrule(lr){3-4} \cmidrule(lr){5-6}
\textbf{Generator ($n$)} & \textbf{Prompts $\to$ Tok.} & \textbf{Mix / AP} & \textbf{AF / Mix} & \textbf{Peak} & \textbf{$R_{0.75/0.50}$ [95\% CI]} & \textbf{Std / Ent / Mix-8} & \textbf{Meta / 1-Call / 4-Shot} \\
\midrule
3.1 Flash-Lite (592) & 31.6\% $\to$ 23.3\% & 1.50 [1.43, 1.58] & 1.03 [0.98, 1.08] & 0.50 & 0.70 [0.52, 0.89] & 0.54 / 0.53 / 0.59 & 0.79 / 0.88 / 0.92 \\
3.5 Flash (592) & 48.5\% $\to$ 25.0\% & 2.63 [2.39, 2.89] & 1.58 [1.33, 1.83] & 0.625 & 0.98 [0.67, 1.36] & 0.68 / 0.63 / 0.72 & 0.79 / 0.86 / 0.85 \\
Gemma 4 31B (229) & 53.3\% $\to$ 37.1\% & 1.88 [1.68, 2.13] & 1.16 [0.88, 1.51] & 0.50 & 0.83 [0.40, 1.71] & 0.65 / 0.61 / 0.69 & 0.71 / 0.83 / 0.88 \\
\bottomrule
\end{tabular*}

\vspace{3pt}
\parbox{\textwidth}{\scriptsize \textit{Notes:} AP: all-pass; Mix: mixed-outcome; AF: all-fail. Primary Var./Tok.\ reports Half-B variance-per-token peak $p_A$ and ratio $R_{0.75/0.50}$ over 500 single-split-per-bootstrap replicates (resampling problems with one fresh 8/8 split per draw). Mixed-only $p^*$ shows parametric log-linear optima for outcome standard deviation (Std), binary entropy (Ent), and $G = 8$ mixed-group probability (Mix-8). Probe AUROC compares out-of-fold prompt metadata (Meta), one Gemini 3.8 Flash verbal call (1-Call), and four Flash-Lite rollouts (4-Shot).}
\end{table*}

\subsection{Token-Cost Asymmetry and the Per-Token Frontier}
\label{subsec:exp_p3}

\textbf{Harder prompts cost more tokens (RQ1):} Decoding cost grows steeply from solved to mixed prompts (Table~\ref{tab:p3_frontier}, Fig.~\ref{fig:p3_frontier}b). Mixed-outcome prompts consume 1.50$\times$ to 2.63$\times$ more output tokens per rollout than all-pass prompts, from 1,022 vs.\ 679 tokens on Flash-Lite to 2,478 vs.\ 941 on 3.5 Flash. The same gap holds in math (1.24$\times$ to 2.28$\times$) and fresh code (1.78$\times$ to 2.84$\times$). All-fail prompts match mixed length on Flash-Lite and Gemma 4 31B and are longer only on 3.5 Flash (1.58$\times$, or 1.32$\times$ with the 26 exclusions restored; CIs in Table~\ref{tab:p3_frontier}). Because solved prompts are short, skipping all-pass prompts recovers 8.3 to 23.5 percentage points less token compute than prompt share suggests. Prompt shares depend on this pool, whereas per-rollout length ratios transfer and show why pruning projections must be reported in tokens rather than prompt counts.

\textbf{Cheap probes screen all-pass prompts (RQ1):} Before decoding a full group (Section~\ref{subsec:prerollout}), cheap active probes consistently outperform prompt metadata (Table~\ref{tab:p3_frontier}). A 4-shot probe costing four Flash-Lite rollouts per prompt reaches 0.85 to 0.92 AUROC, and a single zero-shot verbal difficulty call from Gemini 3.8 Flash reaches 0.83 to 0.88 (592/592 parsed). Both beat zero-cost out-of-fold prompt metadata (0.71 to 0.79) by 0.06 to 0.17 AUROC. The two active probes are not cleanly separable from each other, and fresh-only subsets agree within 0.01 AUROC.

\textbf{Variance per token still peaks near 50\% (RQ2):} Under token-normalized objectives such as DAPO \cite{dapo}, dividing mean reward variance by mean output length is a natural measure of learning signal per decoded token without biasing toward short individual rollouts. To estimate this curve without assuming a functional form or inducing regression to the mean, we split each problem's $G = 16$ rollouts randomly into halves $A$ and $B$ ($h = 8$ each). Half $A$ assigns the pass-rate level $p_A \in \{0, 1/8, \dots, 1\}$, and half $B$ measures mean unbiased variance $\frac{h}{h-1}p_B(1-p_B)$ divided by mean output length across 500 single-split-per-bootstrap draws (Fig.~\ref{fig:p3_frontier}a, Table~\ref{tab:p3_frontier}). No pass-rate level above 0.50 is detectably better than 0.50 on any generator. On Flash-Lite, $p_A = 0.75$ yields significantly lower variance per token than 0.50. On 3.5 Flash, the 2.63$\times$ length gradient flattens the curve across 0.50 to 0.75 ($R_{0.625/0.50} = 1.09$ [0.77, 1.56]), while Gemma 4 31B ($n = 229$) is underpowered.

\textbf{Rightward shifts depend on the criterion (RQ2):} Secondary parametric fits show that shifting above 0.50 depends on the curriculum objective (Table~\ref{tab:p3_frontier}). Fitting a log-linear length curve to mixed prompts and dividing each Section~\ref{subsec:unifying_math} criterion by fitted length shifts mixed-only optima $p^*$ to 0.54 to 0.68 for outcome standard deviation, 0.53 to 0.63 for binary entropy, and 0.59 to 0.72 for mixed-group probability $1 - p^8 - (1-p)^8$. Mixed-group probability shifts furthest right because its flat peak near 0.50 trades little group-survival probability for shorter completions. Restoring all 26 post-collection math exclusions ($n = 618$) leaves every frontier estimate essentially unchanged (Flash-Lite $R_{0.75/0.50} = 0.69$, 3.5 Flash peak 0.625 and $R_{0.75/0.50} = 0.96$, Gemma 4 31B $R_{0.75/0.50} = 0.80$), lowering only 3.5 Flash's all-fail-to-mixed ratio from 1.58$\times$ to 1.32$\times$ as concise consensus-wrong defects re-enter the all-fail bin.

\begin{figure*}[!t]
\centering
\includegraphics[width=\textwidth]{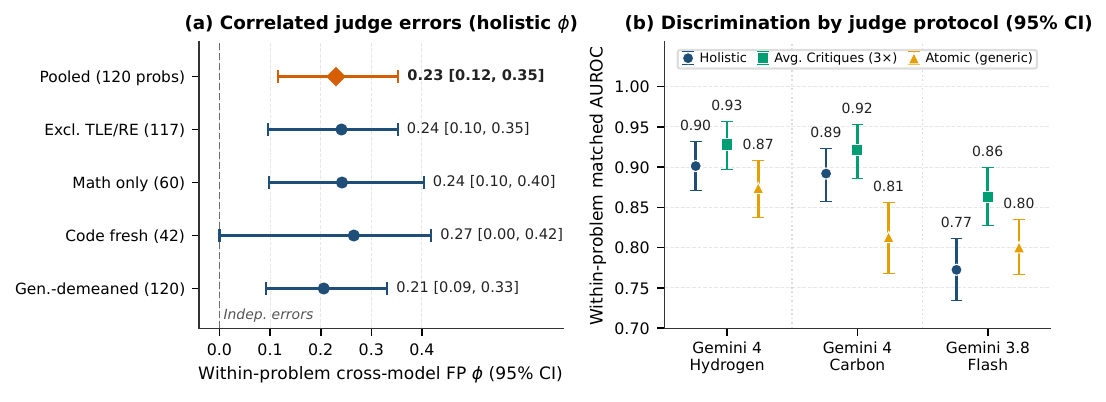}
\caption{Reference-free neural verifier error structure and protocol discrimination on the frozen 704-trace pool (120 problems: 480 wrong and 224 matched correct traces; three Google-lineage judges). (a) Within-problem cross-model holistic false-positive correlation $\phi$ (95\% problem-bootstrap CIs) across pooled traces, non-timeout/RE traces, math, fresh code, and generator-demeaned residuals (dashed line at 0 denotes independent errors). (b) Within-problem matched AUROC (95\% CIs) across protocols and judges.}
\label{fig:p1_verifiers}
\end{figure*}

\begin{table*}[!t]
\centering
\caption{Reference-Free Judge Discrimination, Operating Points, Shortcut Sensitivity, and Token Cost on the 704-Trace Pool (RQ4)}
\label{tab:p1_judges}
\footnotesize
\setlength{\tabcolsep}{0pt}
\begin{tabular*}{\textwidth}{@{\extracolsep{\fill}}l l c c c c c c c@{}}
\toprule
& & \textbf{Parsed} & \textbf{TPR} & \textbf{FPR} & \textbf{Within-Prob.} & \textbf{FPR@80} & \textbf{Shortcut FPR (\%)} & \textbf{Out.} \\
\textbf{Judge} & \textbf{Protocol} & \textbf{(\%)} & \textbf{(\%)} & \textbf{(\%)} & \textbf{AUROC [95\% CI]} & \textbf{(\%)} & \textbf{WA / RE / TLE} & \textbf{Tok.} \\
\midrule
Gemini 4 Hydrogen & Holistic & 99.7 & 73.4 & 6.9 & 0.901 [0.871, 0.931] & 13.7 & 0.0 / 40.0 / 37.5 & 906 \\
& Avg. critiques (3$\times$) & 100.0 & 80.8 & 9.0 & 0.928 [0.897, 0.957] & 8.8 & 3.2 / 40.0 / 43.8 & 2,770 \\
& Atomic rubric (generic) & 86.1 & 68.8 & 5.4 & 0.874 [0.837, 0.908] & 23.5 & 0.0 / 40.0 / 26.7 & 923 \\
\addlinespace[2pt]
Gemini 4 Carbon & Holistic & 99.0 & 51.1 & 2.3 & 0.892 [0.858, 0.923] & 31.8 & 0.0 / 40.0 / 0.0 & 137 \\
& Avg. critiques (3$\times$) & 99.4 & 67.7 & 4.4 & 0.921 [0.886, 0.953] & 26.0 & 0.0 / 40.0 / 18.8 & 927 \\
& Atomic rubric (generic) & 94.0 & 39.1 & 2.6 & 0.813 [0.768, 0.856] & 41.3 & 0.0 / 33.3 / 0.0 & 133 \\
\addlinespace[2pt]
Gemini 3.8 Flash & Holistic & 98.6 & 58.3 & 12.5 & 0.773 [0.734, 0.811] & 43.8 & 6.9 / 70.0 / 0.0 & 202 \\
& Avg. critiques (3$\times$) & 100.0 & 74.1 & 20.2 & 0.863 [0.828, 0.899] & 25.3 & 22.6 / 90.0 / 50.0 & 740 \\
& Atomic rubric (generic) & 99.7 & 67.0 & 18.6 & 0.801 [0.767, 0.835] & 38.7 & 16.1 / 80.0 / 18.8 & 168 \\
\bottomrule
\end{tabular*}

\vspace{3pt}
\parbox{\textwidth}{\scriptsize \textit{Notes:} Pool spans 120 problems (57 mixed and 3 all-fail math; 55 mixed and 5 all-fail code, with 42 fresh and 18 pilot-overlap) yielding 224 matched correct and 480 wrong traces (240 math, 183 public-failing code, 31 wrong-answer [WA], 10 runtime-error [RE], and 16 timeout [TLE] shortcuts). Binary TPR and FPR use parsed verdicts (Avg.\ critiques accepts at mean confidence $\ge 0.5$); Within-Prob.\ AUROC averages across $n = 111$ to $112$ mixed problems; FPR@80 is FPR at 80\% TPR; Out.\ Tok.\ is mean billed output tokens per trace (summed across 3 calls for Avg.\ critiques).}
\end{table*}

\subsection{Correlated Verifier False Positives and Protocol Trade-Offs}
\label{subsec:exp_p1}

\textbf{Judges share mistakes on the same problem (RQ3):} Under identical holistic prompts, reference-free judges do not commit independent false positives within a problem (Fig.~\ref{fig:p1_verifiers}a). Mean within-problem cross-model correlation is $\phi = 0.23$ (95\% problem-cluster bootstrap CI [0.12, 0.35]; permutation $p \approx 0.001$; overall pooled $\phi = 0.33$ [0.13, 0.50]). All three pairs are positive: 0.26 for Carbon vs.\ 3.8 Flash, 0.22 for Carbon vs.\ Hydrogen, and 0.21 for 3.8 Flash vs.\ Hydrogen. The correlation stays positive after excluding timeout and runtime-error shortcuts ($\phi = 0.24$ [0.10, 0.35]), on math alone (0.24 [0.10, 0.40]), and after demeaning by generator identity (0.21 [0.09, 0.33]). Code point estimates are similar but less precise, with CIs reaching zero (0.22 [0.00, 0.37] all code; 0.27 [0.00, 0.42] fresh code). At the trace level, 11 wrong traces fool the strictest holistic judge (Carbon); 10 of those also fool 3.8 Flash and 7 fool all three judges, compared with roughly one overlap expected under independence. Manual inspection confirms that all 11 are genuinely wrong with zero math-grader equivalence misses. Four of the seven unanimous cases share a single hidden-test \texttt{IndexError} on one code problem (\texttt{lcb\_abc392\_f}), which contributes zero within-problem covariance to $\phi$.

\textbf{Why this challenges group mean-centering (RQ3):} Because $\phi$ is computed on within-problem residuals across distinct judges, positive agreement shows that false positives depend on trace content rather than independent per-call coin flips. A single judge's errors are therefore at least partly systematic and potentially learnable by a policy. Averaging three critiques is consistent with this reading, yielding a point estimate of $\phi = 0.29$ [0.19, 0.39] (0.32 on math) as per-call noise averages out, though the increase over holistic grading lies within sampling error. For these judges on this pool, the result is inconsistent with the independent-flip premise of the noise-robustness argument in Section~\ref{subsec:cheap_verifiers}: group mean-centering still cancels prompt-level offsets, but it cannot average away correlated within-problem residuals.

\textbf{Averaged critiques beat holistic judging; generic rubrics do not (RQ4):} Comparing protocols on within-problem matched AUROC yields three practical lessons (Table~\ref{tab:p1_judges}, Fig.~\ref{fig:p1_verifiers}b). First, false-positive rate must always be read beside true-positive rate: Carbon achieves the lowest holistic FPR (2.3\%) only at 51.1\% TPR, rejecting nearly half of valid solutions. Second, averaging three critiques consistently beats a single holistic call across all three judges, with paired AUROC gains of $+0.027$ (95\% CI [$+0.003, +0.049$]) on Hydrogen, $+0.030$ [$+0.002, +0.056$] on Carbon, and $+0.090$ [$+0.055, +0.128$] on 3.8 Flash at 3$\times$ to 7$\times$ higher judge output tokens. Restricting to same-generator pairs shifts AUROC by at most 0.03. Third, our fixed four-item generic atomic rubric never beats averaged critiques. Relative to holistic grading, it significantly lowers AUROC on Carbon ($-0.08$ [$-0.13, -0.04$]), while differences on Hydrogen ($-0.03$ [$-0.06, +0.01$]) and 3.8 Flash ($+0.03$ [$-0.01, +0.07$]) are not statistically significant. Two caveats bound this comparison: this is a static generic checklist rather than the instance-specific, co-evolving rubrics of GenRubric \cite{genrubric} and RLCER \cite{rlcer}, and backend HTTP 503 timeouts caused 6.0\% and 13.9\% missing rubric verdicts on Carbon and Hydrogen (versus 0.0\% to 1.4\% on holistic and averaged critiques).

{\clubpenalty=10000
\textbf{Failure modes across shortcuts and surface cues (RQ4):} Across the small, clustered code-shortcut strata (Table~\ref{tab:p1_judges}), both Gemini 4 judges reject wrong-answer shortcuts (0/31 holistic; 0/30 and 0/28 atomic; 1/31 Hydrogen averaged critiques), runtime-error acceptances are small and clustered on \texttt{lcb\_abc392\_f} (all four of Carbon's holistic runtime-error false positives), and timeout acceptance is judge-dependent (0/16 on holistic Carbon and 3.8 Flash, 6/16 on Hydrogen). Under problem-grouped cross-validation on surface features (200 permutations, Benjamini-Hochberg FDR), false positives are weakly predictable only on 3.8 Flash (AUROC 0.60 to 0.67, $q = 0.012$ across protocols) and not on Hydrogen ($q \ge 0.091$; Carbon had $<15$ holistic or atomic FPs and $q = 0.091$ on averaged critiques). Finally, cosmetic surface-polishing edits on 46 to 50 paired wrong traces produced zero fail-to-pass flips on every judge (McNemar $p \ge 0.25$), showing that this cosmetic edit does not account for the shared judge errors.\par}

\subsection{Scope, Claim Boundaries, and Limitations}
\label{subsec:exp_limits}

\textbf{Claim boundaries:} Our experiments establish two static results: (1)~all-pass prompts cost 1.50$\times$ to 2.63$\times$ fewer tokens than mixed prompts while form-free variance per token shows no detectable gain above 0.50, and (2)~reference-free judge false positives correlate positively within a problem ($\phi = 0.23$ [0.12, 0.35]), which is inconsistent with the independent-flip premise of the noise-robustness argument for these judges on this pool. They do \emph{not} test online RLVR training dynamics, multi-round Goodhart thresholds (Section~\ref{subsec:goodhart}), cross-stage composition speedups (Section~\ref{subsec:compositionality}), or contextual drag during multi-turn repair (Section~\ref{subsec:contextual_drag}); correlated static judge errors do not by themselves quantify closed-loop policy degradation.

\textbf{Methodological limitations:} Five constraints bound these findings:
\begin{enumerate}
    \item \emph{Shared Google lineage:} Both the generators (Gemini 3.1/3.5 Flash, Gemma 4) and all three judges (Gemini 3.8 Flash, Gemini 4 Hydrogen and Carbon) share Google family lineage, introducing a family self-preference confound beyond judge-to-judge lineage. Generator-demeaned $\phi = 0.21$ removes main effects but not generator-by-judge interactions, so scoring the pool with external non-Google families remains necessary.
    \item \emph{Thinking-disabled decoding:} All generators ran with thinking disabled at $T = 0.7$ and $G = 16$; long-thought reasoning models with adaptive thinking budgets may show steeper length gradients.
    \item \emph{Criterion dependence:} Form-free reward variance is one curriculum objective; the secondary criteria of Section~\ref{subsec:unifying_math} shift the parametric optimum to 0.53 to 0.72.
    \item \emph{Data curation and test budgets:} 8.75\% (28/320) of Omni-MATH candidates were excluded for demonstrable source defects (with the 26-exclusion sensitivity run invariant), LiveCodeBench used up to 25 hidden tests under a 4.0\,s timeout, and 80 of 300 code problems overlapped earlier pilots (with fresh-only metrics matching overall results).
    \item \emph{API-hosted models:} Exact reproducibility rests on data artifacts; we commit to releasing the full 22,605-rollout bank, audit logs, and frozen 704-trace pool for external judge scoring.
\end{enumerate}

\begin{table*}[!t]
\centering
\caption{Decision Framework for Selecting Sample-Efficient Self-Training Recipes Across Compute, Data, and Verifier Regimes}
\label{tab:playbook}
\footnotesize
\begin{tabularx}{\textwidth}{@{} >{\raggedright\arraybackslash}p{3.4cm} >{\raggedright\arraybackslash}p{2.5cm} >{\raggedright\arraybackslash}X >{\raggedright\arraybackslash}p{5.45cm} @{}}
\toprule
\textbf{Compute \& Data Regime} & \textbf{Primary Bottleneck} & \textbf{Recommended Algorithmic Stack} & \textbf{Primary Failure Mode \& Mitigation} \\
\midrule
\textbf{1 GPU, minimal seed}\newline (1 to 1,000 tasks, exact verifier) & Prompt scarcity and rapid overfitting & Curate offline CoT (LIMO \cite{limo}, s1 \cite{s1}) or online prompts (LIMR \cite{limr}, Big-Math \cite{bigmath}, 1-Shot RLVR \cite{oneshot}). & \emph{Failure:} Prior elicitation bias \cite{spurious}. \emph{Mitigation:} Ground base model in corpora (SPICE \cite{spice}). \\
\textbf{1 GPU, symbolic tasks}\newline (1,000 logic puzzles) & Trace length and KV-cache footprint & Latent loops: recurrent network (TRM \cite{trm}) with latent noise injection (PTRM \cite{ptrm}). & \emph{Failure:} Causal mask limit \cite{rauba}. \emph{Mitigation:} Loop noise (PTRM \cite{ptrm}) and step loss (LOTUS \cite{lotus}). \\
\textbf{2 to 8 GPUs, zero prompts}\newline (Code sandbox or verifier) & Cold-start synthetic task generation & Execution self-play: AZR \cite{azr} or SSR \cite{ssr}, targeting medium solver pass rates. & \emph{Failure:} Adversarial drift \cite{asp}. \emph{Mitigation:} Real-bug alignment (ASP \cite{asp}) and repo grounding (SSR \cite{ssr}). \\
\textbf{2 to 8 GPUs, raw corpus}\newline (General text, no compiler) & Consensus drift in ungrounded self-play & Asymmetric self-play: SPICE \cite{spice} (open/closed book) over ungrounded voting (R-Zero \cite{rzero}). & \emph{Failure:} Label drift (R-Zero \cite{rzero}). \emph{Mitigation:} Raw text (SPICE \cite{spice}) or tools (Agent0 \cite{agent0}). \\
\textbf{2 to 8 GPUs, 0.5K to 5K tasks}\newline (Long-CoT, binary verifier) & Rollout decoding cost and sparse credit & Context scale (DeepScaleR \cite{deepscaler}), skip all-pass only (GRESO \cite{greso}), dense credit (SDPO \cite{sdpo}, OPSD \cite{opsd}, PRIME \cite{prime}, VAPO \cite{vapo}). & \emph{Failure:} Filter bias \cite{dapo}. \emph{Mitigation:} Skip all-pass only; gate updates (RLSD \cite{rlsd}, CISPO \cite{cispo}). \\
\textbf{8 to 64 GPUs, 5K to 50K tasks}\newline (Open tasks, no rule verifier) & Frontier judge cost and reward hacking & Compact judges \cite{plesner} with co-evolving rubrics (GenRubric \cite{genrubric}, RLCER \cite{rlcer}) or RLSVR \cite{rlsvr}. & \emph{Failure:} Rubric gaming and correlated judge FPs (Sec.~\ref{subsec:exp_p1}). \emph{Mitigation:} Prune zero-variance rubrics online \cite{genrubric} and anchor to execution or symbolic checks. \\
\textbf{Multi-round self-training}\newline (3 or more iterative rounds) & Distribution collapse and shortcut bias & Data accumulation \cite{gerstgrasser} with step gates (NSRSA \cite{nsrsa}, IPT \cite{ipt}, VaG \cite{vag}). & \emph{Failure:} Flawed steps \cite{nsrsa,rsibench}. \emph{Mitigation:} Step auditing (NSRSA \cite{nsrsa}, SAHOO \cite{sahoo}). \\
\bottomrule
\end{tabularx}
\end{table*}

\section{Compositionality, Evaluation Protocol, and Design Playbook}
\label{sec:synthesis}

We now use the framework to analyze how interventions compose across stages, establish a four-part evaluation protocol, and present a practical design playbook.

\subsection{Composing Efficiency Interventions}
\label{subsec:compositionality}

Most efficiency methods are tested individually against baseline GRPO under different token budgets, so multiplying their standalone speedups overstates joint gains. Treating cross-stage combinations as mechanistic hypotheses to be verified under matched token budgets (Section~\ref{subsec:pitfalls}) highlights three regimes:

\textbf{1) Sub-multiplicative (redundant) combinations:} Pre-decode prompt skipping (GRESO \cite{greso}), dynamic mixed-variance sampling (DAPO \cite{dapo}), and post-rollout subset selection (CPPO \cite{cppo}) all remove zero-variance prompt groups and yield diminishing returns when stacked. Moreover, because decoding takes 70\% to 85\% of step time on long chains of thought, backward-only pruning \cite{cppo} is limited by Amdahl's law unless paired with pre-decode skipping or progressive context scaling \cite{deepscaler}.

\textbf{2) Antagonistic (conflicting) combinations:} Several methods clash across stages. First, symmetric variance filters \cite{dapo,greso} drop all-fail prompt groups that hindsight distillation \cite{sdpo,opsd} (using error logs or reference solutions) and entropy shaping \cite{rlzvp} need for learning. Similarly, outcome-gated distillation \cite{rlsd} requires assigning a negative baseline advantage to uniform failures, whereas outcome-trained implicit reward models \cite{prime} and unguided Monte Carlo lookaheads \cite{vineppo} still require non-zero pass rates. Second, aggressive mid-rollout stopping \cite{arrol} deprives variance-maximizing subset selectors \cite{pods} of negative completions. Third, combining asynchronous rollout workers \cite{areal} with quantized actors \cite{qarl} amplifies importance-ratio drift unless controlled by rollout-aligned or sequence-level clipping \cite{gspo}. Finally, noisy judges \cite{plesner} inject fake variance on mastered prompts, so pre-decode filters \cite{greso} must relax their all-pass threshold to match the judge's flip rate and account for correlated within-problem false positives (Section~\ref{subsec:exp_p1}).

\textbf{3) Orthogonal (multiplicative) stack:} Interventions that target separate factors of Eq.~\eqref{eq:efficiency} compose cleanly. An effective stack skips only all-pass prompts before decoding (GRESO \cite{greso}) to save rollout compute while keeping failed groups, applies hindsight distillation (SDPO \cite{sdpo}, RLSD \cite{rlsd}) to extract dense token credit from those failures, runs rollouts on asynchronous workers (AReaL \cite{areal}) to raise GPU throughput, and accumulates data across rounds behind symbolic step gates (NSRSA \cite{nsrsa} and data accumulation \cite{gerstgrasser}) to prevent collapse. As our static audit in Section~\ref{subsec:exp_p3} underscores, however, pre-decode all-pass skipping recovers a smaller fraction of tokens than prompt counts suggest because all-pass groups decode 1.50$\times$ to 2.63$\times$ fewer tokens per rollout than mixed groups.

\subsection{Evaluation Confounds and Reporting Guidelines}
\label{subsec:pitfalls}

Comparisons across sample-efficient post-training papers are often clouded by three evaluation confounds:

\textbf{1) Prompt Count vs.\ Total Token Budget:} Reporting dataset size in prompts alone equates multi-epoch offline SFT \cite{limo,s1} (which performs teacher-forced updates over static traces with zero online decoding) and multi-epoch online RLVR \cite{dapo}, where group rollouts and rejection sampling decode hundreds of times more tokens. Likewise, zero-data self-play methods \cite{azr,rzero} use zero human prompts while decoding billions of synthetic tokens.

\textbf{2) Pre-Training Prior Elicitation vs.\ Skill Acquisition:} Testing on a single base model family can confuse prior elicitation with new skill learning \cite{limo,s1,limr,oneshot}. For example, Qwen2.5-Math-7B gains +21.4 points on MATH-500 even under random rewards, whereas Llama-3 and OLMo-2 do not \cite{spurious}. When base models lack strong domain priors, ungrounded self-play stalls quickly \cite{rzero}. Reliable cross-family gains require grounding in external text corpora \cite{spice}, code interpreters \cite{agent0}, or real repository bugs \cite{asp,gasp}.

\textbf{3) Mode Sharpening (Pass@1) vs.\ Support Expansion (Pass@$k$):} Standard RLVR, even when paired with process credit or self-distillation \cite{prime,vineppo,opsd,sdpo}, raises single-try accuracy (Pass@1) mainly by sharpening probability mass onto existing reasoning paths. Multi-sample coverage at large $k$ (Pass@256) often falls below the base model \cite{yue,si}.

\textbf{Recommended Reporting Protocol:} Future studies should report four standardized metrics: (1)~\emph{seed data and teacher provenance}, listing prompt counts, gold answers, distilled traces (with teacher model), and corpus tokens; (2)~\emph{generated vs.\ trained tokens}, reporting all decoded tokens (including pruned or rejected traces) alongside backpropagated tokens; (3)~\emph{verifier and tool calls}, counting sandbox runs, solver queries, and judge forward passes; and (4)~\emph{multi-family Pass@1 and large-$k$ Pass@$k$ vs.\ GPU-hours}, evaluating wall-clock cost across at least two model families on contamination-resistant benchmarks (LiveCodeBench \cite{lcb}, BugSourceBench \cite{asp}, PostTrainBench \cite{posttrainbench}, and RSIBench-Data \cite{rsibench}).

\subsection{Decision Framework and Open Problems}
\label{subsec:playbook_frontiers}

Table~\ref{tab:playbook} maps hardware, data, and verifier constraints to recommended post-training stacks. Three open challenges remain for future research:
\begin{enumerate}
    \item \textbf{Reconciling Mode Sharpening with Support Discovery:} KL-regularized policy gradients concentrate probability mass on known modes rather than expanding multi-sample coverage \cite{yue,si}. Combining dense credit with quality-diversity archives \cite{si} and grounded exploration \cite{agent0,gasp} is a key direction for improving best-of-$k$ discovery (Max@$k$).
    \item \textbf{Verification in Open-Ended Domains Without External Oracles:} Current self-play relies on code sandboxes \cite{azr,ssr}, symbolic solvers \cite{nsrsa}, source documents \cite{spice}, or inverse checks \cite{rlsvr,wav}. As Section~\ref{subsec:exp_p1} demonstrates, even static reference-free judges exhibit correlated within-problem false positives ($\phi = 0.23$), so preventing co-evolving policies and rubric generators (GenRubric \cite{genrubric}, RLCER \cite{rlcer}) from reinforcing shared blind spots remains an open problem.
    \item \textbf{Reinforcement Learning Within Continuous Latent Loops:} Recurrent latent models (TRM \cite{trm}, PTRM \cite{ptrm}) compress reasoning into fixed-width hidden states, but deterministic recurrence lacks tractable trajectory likelihoods for policy gradients, and deep backpropagation through time uses heavy activation memory. Hybrid models that interleave short latent loops with verifiable token checkpoints offer a promising solution.
\end{enumerate}

\section{Conclusion}
\label{sec:conclusion}
As human-written text and expert annotations reach saturation, the scaling bottleneck for large language models has shifted from raw data availability to the information density of self-generated tokens. Synthetic trajectories are abundant, yet most decoded tokens in standard reinforcement learning pipelines consume memory bandwidth without contributing meaningful gradient signal. Progress in self-training and self-play therefore depends on maximizing capability gain per generated token rather than scaling rollout volume blindly.

Across the four stages of our framework, a clear architectural recipe emerges. Effective pipelines calibrate task difficulty to the policy's current frontier, prune zero-variance prompts and failing prefixes before decoding completes, and replace coarse binary outcome rewards with dense process credit or hindsight self-distillation. At the systems and multi-round levels, decoupling asynchronous low-precision rollout workers eliminates long-tail generation stalls, while accumulating replay buffers behind symbolic step-verification gates prevents model collapse and shortcut exploitation.

Our empirical stress tests on 592 verifiable math and code problems sharpen two operational boundaries of this recipe. On curriculum allocation, decoded token cost rises from all-pass to mixed prompts (1.50$\times$ to 2.63$\times$), trimming the real token savings of all-pass skipping even as form-free variance per token shows no detectable gain above the 50\% pass-rate frontier. On neural verification, reference-free judges share correlated within-problem blind spots ($\phi = 0.23$) and miss hidden-test runtime-error and timeout shortcuts even when averaging critiques improves ranking accuracy, highlighting that within-problem residual errors are not independent across these judges and motivating closed-loop tests against external execution or symbolic checks.

Looking ahead, the central challenge for autonomous self-improvement is moving beyond single-try mode sharpening toward genuine support expansion. Current post-training recipes excel at amplifying reasoning patterns already latent in pre-trained checkpoints, but they struggle to discover novel solution strategies or verify open-ended domains without external oracles. Bridging this gap will require uniting token-efficient credit assignment with grounded environment exploration, compositional task synthesis, and rigorous token-level accounting.

\IEEEtriggeratref{80}
\bibliographystyle{IEEEtran}
\bibliography{custom}

\end{document}